\documentclass[letterpaper]{article} %
\usepackage{aaai2027}  %
\usepackage[hyphens]{url}  %
\usepackage{graphicx} %
\usepackage{natbib}  %
\usepackage{caption} %
\usepackage{graphicx}
\usepackage{booktabs}
\usepackage{amsmath}
\usepackage{booktabs}

\usepackage{makecell}
\usepackage{amssymb}
\usepackage{mathtools}
\usepackage{amsthm}
\usepackage{algorithm}
\usepackage{algorithmic}
\usepackage{multirow}
\usepackage{amssymb}%
\usepackage{pifont}%
\usepackage[table,xcdraw]{xcolor}
\usepackage{newfloat}
\usepackage{graphicx}
\usepackage{subcaption}
\usepackage{listings}
\DeclareCaptionStyle{ruled}{labelfont=normalfont,labelsep=colon,strut=off} %
\floatstyle{ruled}
\newfloat{listing}{tb}{lst}{}
\floatname{listing}{Listing}

\usepackage{booktabs}

\title{Appearance and Structure-aligned  Image Generation  For Domain Adaptive Object Detection}
\author{
    Zhu Xu\textsuperscript{\rm 1},
    Zijing Zhao\textsuperscript{\rm 2},
    Qingchao Chen\textsuperscript{\rm 3},
    Yang Liu\textsuperscript{\rm 1}\corresponding
}
\affiliations{
    \textsuperscript{\rm 1}Wangxuan Institute of Computer Technology, Peking University\\
    \textsuperscript{\rm 2}Lenovo Research, Beijing, China\\
    \textsuperscript{\rm 3}National Institute of Health Data Science, Peking University\\
    xuzhu@stu.pku.edu.cn, zhaozj23@lenovo.com, qingchao.chen@pku.edu.cn, yangliu@pku.edu.cn
}

\begin{document}

\maketitle

\begin{abstract}
Domain Adaptive Object Detection (DAOD) aims to transfer a detector from a labeled source domain to an unlabeled target domain. While existing approaches predominantly tackle this problem from algorithmic perspectives, the potential of data generation remains largely unexplored. In this paper, we identify two critical requirements for effective data generation in DAOD: (1) closing the appearance gap with the target domain while preserving detection label accuracy, and (2) aligning the scene structure, i.e., object scales and spatial distributions, with the target domain. To address these challenges, we propose Appearance and Structure-Aligned Image Generation(ASA), a flexible data generation pipeline that seamlessly integrates with DAOD methods. Our approach comprises two complementary modules: an appearance alignment module that accurately transfers each foreground instance into target-domain style while preserving the precise location control, and a structure alignment module that learns to adapt source layouts to target-like distributions, resembling target domain features from layout structure perspective. ASA supports two flexible configurations: a fully training-free mode using original source layouts for appearance alignment, and an adapted-layout mode equipped with the lightweight structure alignment module for further structure alignment. Extensive experiments on four DAOD benchmarks upon three baseline DAOD methods demonstrate that integrating ASA achieves consistent improvements and establishes state-of-the-art performance. Our code is available at \url{https://github.com/oceanflowlab/ASA}.
\end{abstract}
\section{Introduction}
\label{sec:intro}

Object detection has achieved remarkable progress in recent years, yet its deployment in real-world scenarios is frequently hindered by domain shift, i.e., the distribution discrepancy between labeled training data (source) and unlabeled test data (target). Domain Adaptive Object Detection (DAOD) has emerged as a promising direction, where a detector is trained on a labeled source domain and an unlabeled target domain, with the goal of generalizing well to the target. While existing DAOD methods \cite{chen2018domain,li2022cross,zhao2023masked} have extensively explored solutions, ranging from adversarial feature alignment to self-training, they predominantly operate within the algorithmic space, leaving the data generation perspective largely unexplored.

\begin{figure}[!t]
    \centering
    \begin{subfigure}[b]{0.4\textwidth}
        \centering
        \includegraphics[width=\textwidth]{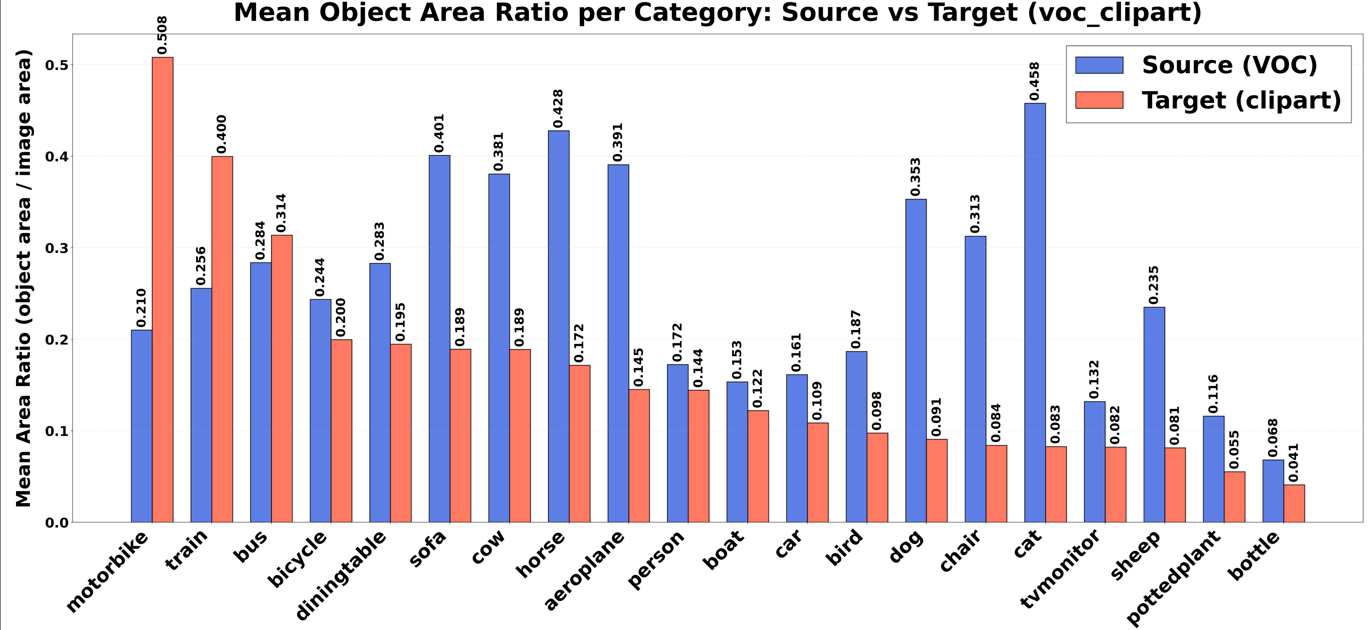}
        \vspace{-6mm}
        \caption{Object Area Ratio Distribution Comparison.}
        \label{fig:exp1}
    \end{subfigure}
    \hfill
    \begin{subfigure}[b]{0.45\textwidth}
        \centering
        \includegraphics[width=\textwidth]{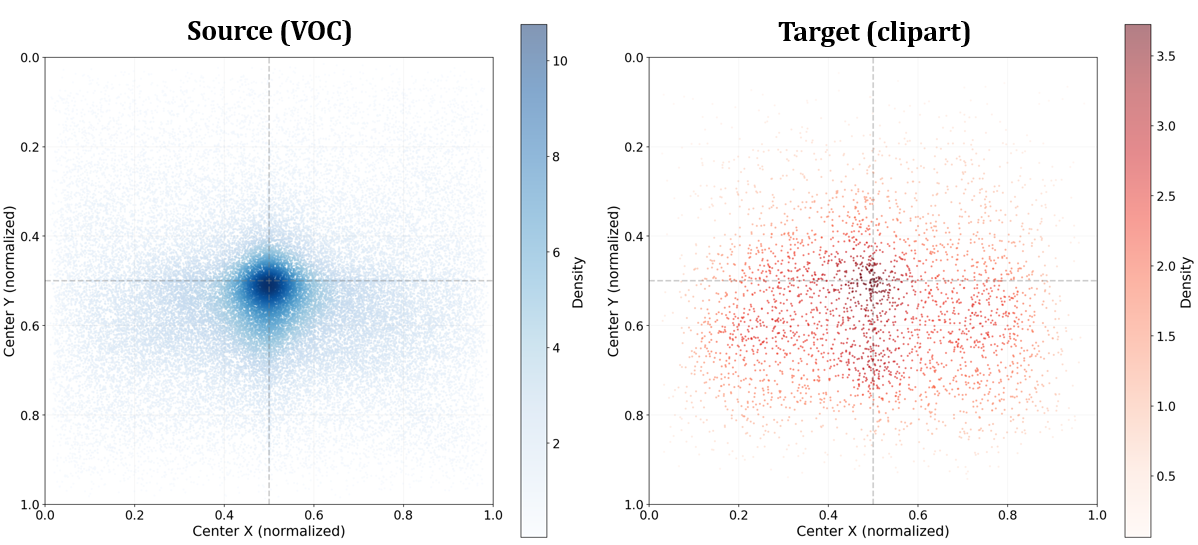}\vspace{-2mm}
        \caption{Object Center Position Distribution Comparison.}
        \label{fig:exp2}
    \end{subfigure}
    \vspace{-3mm}
    \caption{Layout Distribution Discrepancy between source(VOC) and target(Clipart) domain datasets.}
    \label{fig:overall}
\end{figure}
Recent breakthroughs in generative models \cite{flux2024,esser2024scaling,rombach2022high,li2023gligen} have opened up a new possibility to synthesize labeled target-domain-like images to enrich training data. However, generating sufficiently high-quality data for domain-adaptive detection is non-trivial. Through systematic analysis, we identify two fundamental requirements that any effective data generation approach must satisfy: 
(1) the generated data should \textbf{\textit{close the appearance gap with the target domain while preserving object label (category and bounding box) accuracy}}. Directly applying image generation techniques often fails to meet this dual demand: adopting style transfer \cite{styleshot,flux2024} frequently distorts original layouts or alters object categories, compromising label correctness, while layout-to-image generation \cite{li2023gligen,zhu2024odgen} struggles to introduce instances whose appearance sufficiently matches the target domain(see Fig.\ref{fig:visualize} for details), limiting its effectiveness in appearance alignment.
(2) the \textbf{\textit{scene structure, i.e., object scales and position distributions}} must be aligned with the target domain. Beyond appearance discrepancies, we observe that in many DAOD scenarios, the source and target domains also exhibit non-negligible gaps in layout statistics. To quantify this, we conduct a statistical analysis on the widely used VOC $\rightarrow$ Clipart  benchmark, where VOC\cite{everingham2011pascal} serves as source and Clipart\cite{inoue2018cross} serves as target domain. We report the per-category average object area ratio and center-position distribution in Fig.~\ref{fig:overall}. As shown, the two domains exhibit notable discrepancies in both.
It reveal a clear domain shift in scene structure, suggesting that even if appearance is successfully transferred, the generated images may still possess unrepresentative object layouts that could ultimately hurt detection performance on the target domain.

To enable efficient data generation that meets above requirements, we propose Appearance and Structure-Aligned Image Generation(ASA), which can be seamlessly integrated with any existing DAOD method. Our approach consists of two modules:
(1) For \textbf{\textit{appearance alignment}}, we aim to achieve effective adaptation without per-style generation model fine-tuning. Given a source image and a desired layout that specifies where each instance should be placed, we design a foreground inpainting module to accurately places instances into their corresponding positions while faithfully transferring their appearance to the target domain. Specifically, for each instance, we perform either textual style-guided inpainting or visual feature-based pasting with a matched target-domain object, ensuring that the generated foreground reflects the appearance and style of target-domain instances while preserving the location accuracy. The background is subsequently inpainted to complete the full image, followed by a latent normalization that refines overall visual coherence to eliminate potential artifacts. This staged design ensures the generated images retain accurate annotations while achieving high fidelity to the target domain in both global style and instance-level appearance.
(2) For \textbf{\textit{structure alignment}}, we introduce a lightweight layout adaptation module to map source-domain layouts to target-domain ones. Specifically, it employs a classifier trained to judge whether a layout belongs to the target or source domain, and a shifter learns to adjust source layouts to deceive the classifier. Such distribution-level adaptation is deliberately chosen over directly using target pseudo-labels for image generation since the target domain typically show limited samples, and directly copying these limited layouts restricts the diversity of synthesized data. Instead, learning the underlying layout distribution allows us to generate more varied set of target-aligned scene structures for better adaptation.

By combining the two modules, ASA offers flexible and practical generation strategies: it can either preserve the source layout, which is totally training-free, or adopt adapted target-like layout, to guide appearance alignment. Notably, even with the training-free source-layout-only configuration, our method already achieves effective and consistent performance gain. When layout adaptation is further employed, more performance gain is acquired, showcasing the complementary of the two modules. We integrate our method with three advanced DAOD models and evaluate on four benchmarks across three cross-domain scenarios. Experimental results witness stable improvements, and our method yields state-of-the-art performance, validating efficacy.

We summarize the contributions as follows:
(1) We propose ASA, a novel data generation pipeline specifically designed for DAOD, which addresses domain adaptation from a data-centric perspective and can be seamlessly integrated with different existing DAOD algorithms.
(2) We systematically identify and tackle two core challenges in DAOD data generation: (i) appearance alignment with label preservation, addressed by a progressive foreground-focused inpainting module that accurately places and transfers instances into target-domain style; and (ii) scene structure alignment, addressed by a lightweight layout adaptation module that learns target-like layout distributions from limited target data.
(3) Extensive experiments on 4 benchmarks over 3 DAOD baseline models show that integrating our pipeline with existing methods achieves substantial gains and establishes state-of-the-art performance. %

\section{Related work}
\label{sec:related}

\subsection{Domain adaptive object detection(DAOD)}
DAOD aims to train a model with labeled source domain data and unlabeled target domain data.
As the pioneer work of DAOD, \cite{chen2018domain} investigates adversarial feature alignment for Faster R-CNN. Following  works\cite{huang2022aqt,gong2022improving,zhao2023masked,11007146,su2025aoyolo,wen2025ipyolo,kay2025aligndistillunifyingimproving,su2025improved} apply different feature alignment strategies.
Among existing methods, \cite{li2022cross,deng2023harmonious,zhao2023masked} utilize teacher-student framework to achieve leading performances.
While promising progress, they primarily focus on algorithmic solutions for DAOD. In contrast, our work targets in data-centric perspective and introduce a data generation pipeline for target-domain-like labeled data, thereby addressing the DAOD challenge from a data perspective.

% \subsection{Image generation models}

% Text-to-image generation models have been extensively studied and have achieved remarkable results. 
% By adding noise into an image or feature space and training a model to iteratively denoise it, diffusion models\cite{rombach2022high} can generate high-quality, realistic samples from a predefined noise distribution, such as advancements Stable Diffusion \cite{rombach2022high,esser2024scaling}, Flux \cite{flux2024}, and Kandinsky \cite{vladimir2024kandinsky}. 
% %To further enhance scalability and performance, \cite{peebles2023scalable} integrates diffusion models with transformers, effectively leveraging larger training datasets.
% %Open-source models such as Stable Diffusion \cite{rombach2022high,esser2024scaling}, Flux \cite{flux2024}, and Kandinsky \cite{vladimir2024kandinsky} leverage large-scale image datasets with advanced architectures, and 
% Further research has introduced enhanced control mechanisms\cite{zhang2023adding,ye2023ip-adapter} to enable the regulation of image content or layout. 
% Another line of inquiry has applied diffusion models to image-to-image translation \cite{brooks2023instructpix2pix,gao2024styleshot}. 
% However, our task of generating data for DAOD necessitates images that seamlessly integrate the target domain style and appearance of specific instances while preserving the original source layout. 
% Existing approaches either struggle to maintain the layout or lack the structured mechanism to incorporate specific instances, rendering them unsuitable for our objectives.

\vspace{-2mm}
\subsection{Object Detection Data Generation}
Pre-trained models have been used to construct pseudo supervision for diverse visual understanding tasks, including scene graph generation~\cite{chen2023video,xu2025trkt}, visual grounding~\cite{jiang2022pseudoq,liu2026confidence}, and object detection~\cite{zhang2023diffusionenginediffusionmodelscalable,11164381}.
Specifically, for object detection, several studies further leverage pseudo-labels to guide image generation, constructing large-scale image-annotation pairs with controlled object layouts to facilitate detector training~\cite{pan2025earthsynthgeneratinginformativeearth,liu2025controlcopypastecontrollablediffusionbased}.
However, DAOD data generation presents additional challenges.
It not only demands precise layout control but also requires the integration of target-domain style and instance-level details.
While existing methods excel at maintaining bounding box-constrained layouts, they fall short in aligning the generated images with the target-domain appearance and structure.
\begin{figure*}[!th]
  \centering
   \includegraphics[width=0.9\linewidth]{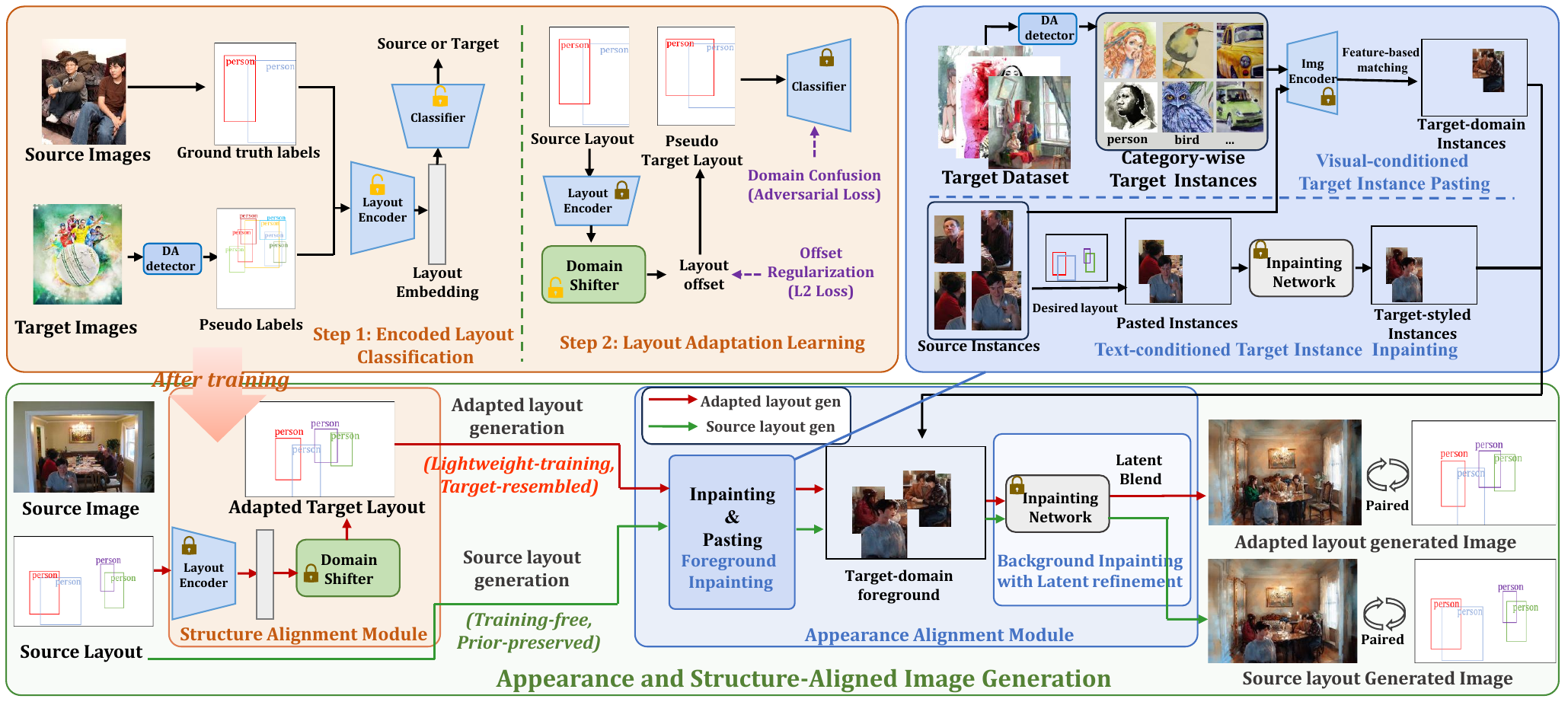}
   \vspace{-2mm}
   \caption{Overview of our Appearance and Structure-Aligned Image Generation(ASA), which comprises Appearance Alignment and Structure Alignment Module. \textit{Structure Alignment} comprises a layout encoder and classifier to judge whether a layout follows target domain distribution, and a domain shifter to adapt source layout towards target domain. \textit{Appearance Alignment} applies foreground inpainting, altering between \textit{text-conditioned inpainting} and \textit{visual-conditioned pasting} to acquire target-domain foreground on desired layout, followed by background inpainting with latent refinement to acquire final image. ASA offers two configurations, either using source layout(training-free), or adapted target layout(lightweight training), both of which yields images not only visually close to target domain, but also paired with accurate object detection labels suits DAOD task learning.  }
   
   \label{fig:method}
\end{figure*}

To address these challenges, our image generation pipeline exploits the spatial information encoded in target-domain pseudo-labels to guide instance retrieval and layout adaptation, enabling the generation of training images with aligned appearance and structure for DAOD.

\section{Method}
\label{sec:method}
\subsection{Problem formulation}
\noindent\textbf{Domain Adaptive Object Detection(DAOD)}: Given a labeled source dataset $D_s = \{(x_s^i, y_s^i)\}_{i=1}^{N_s}$ of size $N_s$ and an unlabeled target dataset $D_t = \{x_t^i\}_{i=1}^{N_t}$ of size $N_t$, where $x$ denotes image and $y=\{(b_j, c_j)\}_{j=1}^{N_{o}}$ denotes object detection annotations, including bounding boxes $b_j$ and their corresponding categories $c_j$, with $N_o$ being the instance count in the image. DAOD aims to train a detector leveraging both $D_s$ and $D_t$, and evaluate its performance on the target domain.

\noindent\textbf{Data Generation for DAOD:} It aims to generate target-domain-like data $\hat{D} = \{(\hat{x}^i, \hat{y}^i)\}_{i=1}^{M}$ conditioned on a \textbf{desired layout} $\hat{y}$. The generated images $\hat{x}^i$ are expected to satisfy two criteria: (1) \textit{\textbf{layout faithfulness:}} the spatial arrangement of objects strictly follows $\hat{y}^i$, ensuring accurate object detection supervision; and (2) \textit{\textbf{appearance alignment:}} both the global image style and instance-level appearance are faithfully transferred to match the target domain.

\subsection{Method overview}

To generate target-domain-like images that satisfy the above two criteria, we propose Appearance and Structure-Aligned Image Generation (ASA) pipeline, which consists of two modules, as illustrated in Fig.~\ref{fig:method}. 
\textbf{Appearance Alignment} takes a source image and a desired layout as input, progressively transforms the appearance of both foreground instances and background to match the target domain. With the efficiency consideration, it employs a pre-trained image generation model in a training-free manner with following key designs:
(1) foreground inpainting, which transfers each source instance into target-domain style through either text-conditioned inpainting or visual-conditioned instance pasting;
(2) background inpainting with latent-based refinement, which complements the background content with a latent normalization to eliminate disharmonious boundaries and produces the final high-quality image. \textbf{Structure Alignment} learns to adapt source-domain layouts to target-like distributions. It employs a lightweight domain encoder-classifier-shifter triple, where  classifier is trained to distinguish encoded source layouts from target ones, and the shifter learns to modify source layouts to deceive the discriminator. This yields adapted layouts that statistically resemble the target domain while maintaining sufficient diversity.
 By combining these two modules, ASA offers flexible generation strategies: it can either preserve the original source layout (fully training-free) or adopt the adapted target-like layout (with lightweight training) to guide the appearance alignment.
\subsection{Appearance Alignment Module}

To seamlessly integrate target domain appearances while accurately maintaining the desired bounding box layout, this module comprises two following steps:
\vspace{-2mm}
\subsubsection{Foreground Inpainting.}
We progressively process each source instance to a new canvas with two complementary strategies for instance-level transformation: text-conditioned inpainting and visual-conditioned instance pasting.

\noindent\textit{(1) Text-conditioned Target Instance Inpainting.} We leverage the inpainting pipeline of an image generation model to transform source domain instances. Upon an empty canvas $h_0$, we progressively add instances onto it. For the $i$-th instance with its desired bounding box $b_{d}^i$ with label $c_{d}^i$, we paste the original source instance on canvas as $h_i$, generate a mask based on the bounding box area $\mathrm{Mask}(b^i)$, and perform inpainting within the mask area using a text prompt template: $t_i=\texttt{\small A}~\{\texttt{\small target style prompt}\}~ \{c_d^i\}$, where $\texttt{\small target style prompt}$ is a dataset-level description of the target domain. The output of this iteration is:
\begin{equation}
\label{eq:inpaint}
    h_i^* = \mathrm{Inpaint}(h_i;\mathrm{Mask}(b_d^i);t_i)
\end{equation}
where $\mathrm{Inpaint}(x;m;t)$ denotes performing inpainting on the mask area $m$ of the image $x$ with text prompt $t$. With advanced inpainting models, each instance is transformed into the target domain style while remaining in desired area. As it iterates, the inpainting of later instances takes into account the style of earlier ones to yield seamless style integration.

\noindent\textit{(2) Visual-conditioned Target Instance Pasting.} While inpainting effectively transfers style based on target domain prompts, it falls short in integrating specific target domain instances. We then propose to paste matched target domain instances onto the canvas. Since we can not access to target domain labels, we employ a domain adaptive object detector to predict pseudo labels of target images:
    $\hat{y_t} = (\hat{b_t}, \hat{c_t}) = \mathrm{DAOD}(x_t)$.
To filter out potential incorrectly predicted target instances in these pseudo labels, we propose a feature-based matching strategy. We first crop and resize the patches of the predicted bounding boxes to the same size $N_p \times N_p$, and extract features using the image encoder $E_{\mathrm{Img}}$ of the inpainting model:
    $f_t^j = E_{\mathrm{Img}}(\mathrm{Resize}(\mathrm{Crop}(x_t, \hat{b_t}^j)))$,
where $j$ denotes the $j$-th predicted bounding box of $x_t$. We extract the feature $f_s$ of ground truth bounding boxes of source samples using the same operation. Among all patch features in the target domain dataset, we retrieve the top $K$ patches based on feature cosine similarity $s = \mathrm{cos}(f_s, f_t)$ and randomly select one as target instance that is content-similar . 
This simple yet effective feature-based instance matching approach leverages the capabilities of a pretrained image encoder to effectively filter out incorrectly predicted target instances. For each source domain instance with desired bounding box $b_d^i$, the matched target domain object $o^i$ is resized to the size of $b_d^i$ and pasted at the position of $b_d^i$ on the canvas:
\begin{equation}
\label{eq:paste}
    h_i^* = \mathrm{Paste}(h_i;\mathrm{Resize}(o^i);b_d^i)
\end{equation}
where $\mathrm{Paste}(x,o,b)$ denotes pasting the image $o$ on the image $x$ at position $b$. We alter between inpainting as in \eqref{eq:inpaint} or pasting as in \eqref{eq:paste} for each instance to effectively incorporates target domain instances while maintaining diversity.

\vspace{-1mm}
\subsubsection{Background Inpainting with Latent Refinement.}
After processing all foreground instances on the canvas, we inpaint the background of the source image. We paste the original background on the canvas, mask out all foreground areas, and perform inpainting using text prompt $t_{bg}=\{\texttt{\small target style prompt}\}~\texttt{\small background}$. However, since inpainting and pasting often leave disharmonious edges along foreground boundaries, we further introduce a latent refinement process, applying latent normalization to balance the foreground and background in the latent space. Specifically, for the latent feature map $l\in \mathbb{R}^{c\times H\times W}$, we split it into foreground features $l_{fg}\in \mathbb{R}^{c\times N_{fg}}$ and background features $l_{bg}\in \mathbb{R}^{c\times N_{bg}}$ based on the foreground/background mask. We calculate the mean and standard deviation $\mu_{fg},\sigma_{fg}, \mu_{bg}, \sigma_{bg} \in \mathbb{R}^{c}$, determine the final statistics by:
\begin{equation}
       \fontsize{10pt}{8pt}\selectfont \mu = \alpha \cdot \mu_{fg} + (1 - \alpha) \cdot \mu_{bg},
    \sigma = \beta \cdot \sigma_{fg} + (1 - \beta) \cdot \sigma_{bg} 
\end{equation}
\vspace{-5mm}
\begin{equation}
    l_{k}^*=(l_{k} - \mu_{k}) \cdot \frac{\sigma}{\sigma_{k}} + \mu ,
    l^* = \mathrm{Concat}(l_{fg}^*, l_{bg}^*)
\end{equation}
where $\alpha, \beta$ are hyper-parameters, $k$ denotes $fg$ or $bg$. The normalized feature $l^*$ exhibits consistent statistics across foreground and background and reduces the disparity between regions, which are then passed to an Image-to-Image model, guided by the text prompts that describe the spatial positions of bounding boxes, to produce the final image.
\vspace{-2mm}

\subsection{Structure Alignment Module}

Beyond appearance discrepancies, we observe that some source and target domains often exhibit non-negligible gaps in scene structure, i.e., object scales and spatial distributions. To align the layout statistics with the target domain, we introduce a lightweight layout adaptation module that learns to map source-domain layouts to target-domain ones.

\noindent\textbf{Layout Encoding.} We represent image layout in a compact yet informative form by denoting each object with following elements: the normalized bounding box center coordinates $(c_x, c_y)$,  box width $w$ and height $h$, area ratio $a$ over the whole canvas representing the object's relative size, and the object category label $e_c$. Then $j$-th instance layout is denoted as: $z^j = \mathrm{Concat}(c_x^j, c_y^j, w^j, h^j, a^j, e_c^j) \in \mathbb{R}^{6}$. Then we concatenate all instances' layout features and pad it to produce a fixed-length layout representation $Z \in \mathbb{R}^{N_l*6}$, where $N_l$ is the fixed object length. Then a layout encoder $\mathcal{E}$ is adopted to encode $Z$ into layout embedding $F = \mathcal{E}(Z) \in \mathbb{R}^{N_l*D}$, where $D$ denotes feature dimension. 

\noindent\textbf{Adversarial Layout Adaptation.} We formulate layout adaptation as a two-stage training procedure. In the first stage, we train a layout classifier $\mathcal{D}$ to distinguish between source  and target layouts, since target labels are not accessible, we use DAOD generated pseudo-target layouts for training. Specifically, we encode source layouts into layout embedding $F_s$, and target pseudo-layouts into embedding $F_t$ to train $\mathcal{D}$ with a BCE Loss.
Then in the second stage, we freeze encoder $\mathcal{E}$ and classifier $\mathcal{D}$, then train a domain shifter $\mathcal{S}$ to adapt source layouts toward the target domain. The domain shifter takes the encoded source layout $F_s$ as input and predicts a layout offset $\Delta Z = \mathcal{S}(F_s)$. The adapted layout is then obtained by $ \tilde{Z} = Z_s + \Delta Z$. 
The training objective of the domain shifter comprises an adversarial loss that encourages the adapted layout to be classified as target-like by the classifier:
\begin{equation}
    \mathcal{L}_{\text{adv}} = -\mathbb{E}_{Z_s \sim D_s}[\log \mathcal{D}(Z_s + \mathcal{S}(F_s))]
\end{equation}
and a regularization loss penalizes the magnitude of the predicted offset to prevent overly drastic modifications that would break the semantic coherence of the layout
    $\mathcal{L}_{\text{reg}} = \|\mathcal{S}(F_s)\|_2$.
The total training objective for domain shifter is:
\begin{equation}
    \mathcal{L}_S = \mathcal{L}_{\text{adv}} + \mathcal{L}_{\text{reg}}
\end{equation}
Through this, domain shifter learns to predict minimal yet effective offsets that transform source layouts towards the target distribution.
We deliberately choose this distribution-level learning strategy over directly using target pseudo-labels for layout generation because target-domain images are limited in number, directly copying these limited layouts restricts the diversity of synthesized data and hinders generalization. Instead, learning the underlying layout distribution from them allows us to generate a broader and more varied set of target-aligned scene structures, ultimately benefiting detector training on the target domain.
\vspace{-2mm}
\vspace{-1mm}
\subsection{Flexible Generation Strategies}
\vspace{-1mm}
Our pipeline offers two flexible configurations for layout input, catering to different application scenarios:

\noindent\textbf{\textit{Source Layout Generation (Training-Free).}} we directly use the original source layout $y_s$ as desired layout $\hat{y}$ for appearance alignment, which is  training-free. The appearance alignment accurately places and transforms each source instance according to $y_s$, preserving the rich object placement priors inherent in the high-quality source object detection labels. 

\noindent\textbf{\textit{Adapted Layout Generation (Lightweight Training).}} For scenarios where the source and target domains exhibit substantial structure gaps, we first apply structure alignment to adapt $y_s$ to a target-like adapted layout $\tilde{y} = G(y_s)$, which is then used to guide appearance alignment. This configuration requires lightweight adversarial training on layouts but yields layouts that statistically resemble the target domain. Notably, our structure alignment module is extremely lightweight with only approximately 1.3M parameters, which is negligible compared to image generation pipeline($\sim$ 2.5B params), introducing minimal additional computational overhead.

\vspace{-1mm}
\section{Experiments}
\label{sec:exp}

\subsection{Experimental Setting}
\label{sec:exp:datasets}
\noindent\textbf{Datasets.} Following existing DAOD approaches \cite{inoue2018cross,zhao2023masked}, we evaluate our method on 4 benchmarks across 3 cross-domain scenarios: \textbf{\textit{Real-to-artist}}: VOC
\cite{everingham2011pascal}$\rightarrow$clipart\cite{inoue2018cross} and VOC
\cite{everingham2011pascal}$\rightarrow$Watercolor\cite{inoue2018cross}. \textbf{\textit{Weather adaptation}}: 
Cityscapes\cite{cordts2016cityscapes} $\rightarrow$Foggy Cityscapes\cite{sakaridis2018semantic}. 
\textbf{\textit{Sim-to-real}}: Sim10k\cite{sim10k}$\rightarrow$Cityscapes\cite{cordts2016cityscapes}.

\begin{table*}[!t]
  \centering
 \footnotesize

  \begin{minipage}[t]{0.23\textwidth}
    \centering
    
    \resizebox{\linewidth}{!}{
      \begin{tabular}{c|c}
        \toprule
        Method & mAP \\
        \midrule
        Source &  23.9 \\
        \midrule
        UMT\cite{deng2021unbiased}  & 44.1 \\
        AT\cite{li2022cross} & 45.7 \\
        CMT\cite{cao2023contrastive}  & 47.0 \\
        DA-Ada\cite{li2024ada}& 48.0 \\
        CAT\cite{kennerley2024cat}  & 49.1 \\
        SEEN-DA\cite{seen} & 47.9 \\
        \midrule
        MRT\cite{zhao2023masked}  & 29.8 \\
        \rowcolor{gray!5}\textit{\textbf{+Ours(src.)}} & 37.8(\textcolor{red}{+8.0})\\  
        \rowcolor{gray!10}\textit{\textbf{+Ours(adpt.)}} & 40.1(\textcolor{red}{+10.3})\\   
        \midrule
        FGT\cite{fgt} & 49.8\\
        \rowcolor{gray!5} \textit{\textbf{+Ours(src.)}} & 51.6(\textcolor{red}{+1.8})\\
        \rowcolor{gray!10} \textit{\textbf{+Ours(adpt.)}} & \underline{52.8}(\textcolor{red}{+3.0})\\
        \midrule
        DDT\cite{ddt} & 48.1 \\
        \rowcolor{gray!5} \textit{\textbf{+Ours(src.)}}& 51.7(\textcolor{red}{+3.6})\\
        \rowcolor{gray!10} \textit{\textbf{+Ours(adpt.)}}& \textbf{53.4}(\textcolor{red}{+5.3})\\
        \bottomrule
      \end{tabular}}    \vspace{-3mm}
      \caption*{(a) VOC $\rightarrow$ Clipart.}

  \end{minipage}
  \hfill
  \begin{minipage}[t]{0.24\textwidth}
    \centering
   
    \resizebox{\linewidth}{!}{
      \begin{tabular}{c|c}
        \toprule
        Method & mAP \\
        \midrule
        Source & 21.6 \\
        \midrule
        SCL\cite{shen2019scl} & 55.2 \\
        UMT\cite{deng2021unbiased}  & 58.1 \\
        D-Adapt\cite{jiangdecoupled}& 57.5 \\
        AT\cite{li2022cross}  & 59.9 \\
        GDD\cite{gdd}& 54.2\\
        \midrule
        MRT\cite{zhao2023masked}  & 30.6 \\
        \rowcolor{gray!5}\textit{\textbf{+Ours(src.)}} & 42.8(\textcolor{red}{+12.2})\\
        \rowcolor{gray!10}\textit{\textbf{+Ours(adpt.)}}& 42.8(\textcolor{red}{+12.2})\\
        \midrule
        DDT\cite{ddt} & 56.2 \\
        \rowcolor{gray!5}\textit{\textbf{+Ours(src.)}}  & 61.0(\textcolor{red}{+4.8})\\
        \rowcolor{gray!10}\textit{\textbf{+Ours(adpt.)}} & 61.7(\textcolor{red}{+5.5})\\
        \midrule
        FGT\cite{fgt} & 58.7\\
        \rowcolor{gray!5} \textit{\textbf{+Ours(src.)}} & \underline{62.0}(\textcolor{red}{+3.3})\\
        \rowcolor{gray!10} \textit{\textbf{+Ours(adpt.)}} & \textbf{62.8}(\textcolor{red}{+4.1}) \\
        \bottomrule
      \end{tabular}}    \vspace{-3mm}
       \caption*{(b) VOC $\rightarrow$ Watercolor.}

  \end{minipage}
  \hfill
  \begin{minipage}[t]{0.23\textwidth}
    \centering
  
    \renewcommand{\arraystretch}{1.15}
    \setlength{\tabcolsep}{4pt}
    \resizebox{\linewidth}{!}{
      \begin{tabular}{c|c}
        \toprule
        Method & mAP(car) \\ \midrule
        Source & 34.5 \\
        \midrule
        {TDD} ~\cite{tdd} & 53.4 \\
        {MGA} ~\cite{zhou2022mga} & 54.1 \\
        {OADA} ~\cite{oada} & 59.2 \\
        {CIGAR} ~\cite{CIGAR} & 58.5 \\
        {NSA} ~\cite{nsa} & 56.3 \\
        SEEN-DA\cite{seen} & \underline{67.1} \\
        \midrule 
        MRT\cite{zhao2023masked} & 60.2\\
        \rowcolor{gray!5}\textit{\textbf{+Ours(src.)}} & 62.7 (\textcolor{red}{+2.5})\\
        \rowcolor{gray!10}\textit{\textbf{+Ours(adpt.)}} & 63.4 (\textcolor{red}{+3.2})\\
        \midrule
        DDT\cite{ddt} & 62.5 \\
        \rowcolor{gray!5}\textit{\textbf{+Ours(src.)}} & 63.9(\textcolor{red}{+1.4})\\
        \rowcolor{gray!10}\textit{\textbf{+Ours(adpt.)}} & 64.1(\textcolor{red}{+1.6})\\
        \midrule
        FGT\cite{fgt} & 63.4\\
        \rowcolor{gray!5}\textit{\textbf{+Ours(src.)}} & 65.4(\textcolor{red}{+2.0}) \\
        \rowcolor{gray!10}\textit{\textbf{+Ours(adpt.)}} & \textbf{68.9}(\textcolor{red}{+5.5}) \\      
        \bottomrule
      \end{tabular}}    \vspace{-3mm}
        \caption*{(c) Sim10K $\rightarrow$ Cityscapes.}

  \end{minipage}
  \hfill
  \begin{minipage}[t]{0.25\textwidth}
    \centering
   
    \renewcommand{\arraystretch}{1.15}
    \setlength{\tabcolsep}{4pt}
    \resizebox{\linewidth}{!}{
      \begin{tabular}{c|c}
        \toprule
        Method  & mAP \\
        \midrule
        Source  & 26.9 \\
        \midrule
        AT\cite{li2022cross}  & 47.4 \\
        DSD-DA\cite{feng2023dsd}   & 52.3 \\
        CMT\cite{cao2023contrastive}& 50.3 \\
        CAT\cite{kennerley2024cat} & 52.5 \\
        SOCCER\cite{cui2024stochastic} & 51.1 \\
        VSPA\cite{krishna2025visuallysimilarpairalignment}& 42.7\\
        DT\cite{dt} & 55.4\\

        SEEN-DA\cite{seen}& \textbf{57.5} \\ 
        \midrule
        DDT\cite{ddt} & 49.6 \\
        \rowcolor{gray!5}\textit{\textbf{+Ours(src.)}}  & 53.1(\textcolor{red}{+3.5})\\
        \midrule
        FGT\cite{fgt} & 50.7   \\
        \rowcolor{gray!5}\textit{\textbf{+Ours(src.)}} &54.0(\textcolor{red}{+3.3})\\
        \midrule
        MRT\cite{zhao2023masked}  & 51.2 \\
        \rowcolor{gray!5}\textit{\textbf{+Ours(src.)}}  & \underline{55.8}(\textcolor{red}{+4.6})\\
        \bottomrule
      \end{tabular}}    \vspace{-3mm}
       \caption*{(d) Cityscapes$\rightarrow$Foggy.}

  \end{minipage}  \vspace{-3mm}
   \caption{Comparison on four DAOD benchmarks. \textbf{Bold} represents the best performance, \underline{underline} represents second-best. }
  \label{tab:main_1}

\end{table*}

\noindent\textbf{Implementation Details.}
We employ Stable Diffusion-3.5 medium \cite{esser2024scaling} for image generation with InpaintingPipeline and Img2ImgPipeline provided by diffusers \cite{platen2022diffusers}. 
In latent normalization, we use $\alpha=0.8$ and $\beta=0.8$.
For all DAOD baselines, we use ResNet-50 with FPN as the backbone for fair comparison.
We employ our generated target-domain-like images in combination with labeled source-domain images.
During foreground inpainting, we filter the predictions of DAOD methods based on classification confidence score thresholds. 
We employ three advanced DAOD methods  MRT \cite{zhao2023masked}, DDT\cite{ddt}, and FGT\cite{fgt} as baselines, and exert our method on it to report two numbers, separately \textbf{use original source layout}(\textbf{\textit{src.}}) and \textbf{use adapted layout}(\textbf{\textit{adpt.}}). 

\subsection{Comparing with other approaches}
As demonstrated in Table.\ref{tab:main_1}, in \textbf{\textit{real-to-artistic}} and \textbf{\textit{sim-to-real}} scenarios where the target domain exhibits a substantial domain gap on both appearance and structure, our generated images on source image layout (\textit{\textbf{Ours(src.)}}), which is totally training-free, consistently improves all three baseline models' performance, such as +8.0 mAP on MRT for VOC$\rightarrow$Clipart. Further adopting our structure alignment to modify the desired layouts, our method(\textit{\textbf{Ours(adpt.)}}) yields further performance gain, indicating that with a layout more close to target domain, the data can better help model to understand the underlining target distribution for improvement, achieving state-of-the-art results on three benchmarks. Note that our structure alignment is lightweight with negligible additional parameters($\sim$1.3M) within image generation pipeline($\sim$2.5B), showing high efficiency.  Further in \textbf{\textit{weather adaptation}} scenarios where the domain discrepancy for layout structure is not that obvious, we only adopt source layout to generate images(\textit{\textbf{Ours(src.)}}), and also observe consistent performance gain on all baseline models, indicating that even in a training-free manner, our method can produce high-quality images suitable for DAOD tasks with accurate object labels and aligned appearance with target domain.

\subsection{Ablation studies and analysis}
\noindent\textbf{Component-wise ablation study.}
To rigorously evaluate the contribution of each module, we present an ablation study in Table \ref{tab:ablation_module} with MRT as baseline on VOC$\rightarrow$Clipart.
We systematically decompose our pipeline to analyze the impact of foreground inpainting and pasting, latent normalization and structure alignment. We can observe that:
(1) Using Foreground Inpainting or Foreground Pasting (Row 2-3) yields significant improvements over the baseline (Row 1), while introducing both witness further improvement(Line 6), confirming that combining inpainting and pasting is crucial for the balance of style consistency and instance fidelity. 
(2) Removing Latent Normalization from the full pipeline (Row6-7) causes a performance drop, which highlights the vital role in harmonizing the feature distributions of pasted foregrounds and inpainted backgrounds, mitigating boundary artifacts.
(3) By introducing structure alignment (Row 7-8), we observe further performance gain, as structure alignment provides more layout priors to the generation process, ensuring better alignment with the target domain in layout perspective.

\begin{table}[!h]
    \centering
    \begin{minipage}[t]{0.4\textwidth}
      \centering
      
      \resizebox{0.85\textwidth}{!}{
      \begin{tabular}{c|cc|c|c|c}
        \toprule
        Row & Fg-inp & Fg-pst & L-n & SA & mAP \\
        \midrule
        1 & - & - & - & -  & 29.8 \\
        2 & \checkmark & -  & - & - & 32.4 \\
        3 & - & \checkmark  & - & - & 31.6 \\
        4 & \checkmark & -  & \checkmark & - & 33.7 \\
        5 & - & \checkmark  & \checkmark & - & 33.0 \\
        6 & \checkmark & \checkmark  & - &  -&  37.2 \\
        7 & \checkmark & \checkmark  & \checkmark & - & 37.8 \\
        8 & \checkmark & \checkmark & \checkmark & \checkmark & \textbf{40.1} \\
        \bottomrule
      \end{tabular}}  \vspace{-2mm}
      \caption{Component ablation. ``Fg-inpaint”/``Fg-paste”: foreground inpaint/paste. ``L-n”: latent normalization. ``SA": strucure alignment.}
    
      \label{tab:ablation_module}
    \end{minipage}
    \hfill
    \begin{minipage}[t]{0.48\textwidth}
    \centering
    
    \resizebox{\textwidth}{!}{
    \begin{tabular}{l|c|c|c|c}
    \toprule
    Method & Use Type & \makecell[c]{Generation Time\\(s/image)}&API Cost($\$$) & mAP \\
    \midrule
    MRT(baseline) & - & - & - &29.8 \\
    \midrule
    +HiCO\cite{hico} & Layout2Img &- &- &30.6 \\
    +GLIGEN \cite{li2023gligen} & Layout2Img &4.5&-&30.1 \\
    +GLIGEN(FT) & Layout2Img &4.5&-& 33.5 \\
    +StyleShot\cite{styleshot} & Style Transfer&9.7 &-& 34.7 \\
    +SD3.5 \cite{esser2024scaling} & Style Transfer&10.7 &-& 35.5 \\
    +\textbf{Ours (SD3.5-medium)} & Both& 13.2 &-& 38.2 \\
     +\textbf{Ours (FLUX.1-dev)} & Both& 18.9&-& \textbf{38.4} \\
     \midrule
     + GPT-4o & Style Transfer & 15.6 & 21.7& 36.7 \\
     +Nano Banana Pro & Style Transfer & 25 & 45.2 &38.0 \\
    \bottomrule
    \end{tabular}}    \vspace{-2mm}
    \caption{Comparison with other image generation techniques. ``GLIGEN(FT)" denotes GLIGEN fine-tuned by our generated target-domain-like images. Tested on VOC$\rightarrow$Clipart.}

    \label{tab:gen_baselines}
    \end{minipage}
\end{table}

\noindent\textbf{Comparison with other Generative Models.}
We compare model against other advanced generative models for data generation in Table \ref{tab:gen_baselines}.
We include \textit{Layout-to-Image} models (GLIGEN \cite{li2023gligen}, HiCO\cite{hico}), \textit{Style Transfer} methods (StyleShot\cite{styleshot}), and adopt Img2Img pipeline of Stable Diffusion 3.5\cite{esser2024scaling} for style transfer as well. We also experiment with fine-tuning GLIGEN on our generated data (``GLIGEN(FT)'') and then using it to generate new training samples. Finally we include recent commercial method Nano Banana Pro. For fair comparison, all methods are used to generate an equal number of images (e.g., 1000) under the same computational budget, and the DAOD model training configuration are all identical. We can observer that:
(1) Direct generation using layout-to-image or style transfer models underperforms our method, as they fail to balance the target style and required layout, yielding sub-optimal training samples for DAOD. 
(2) While fine-tuning GLIGEN on our data improves its performance, it still falls short of our direct generation pipeline, suggesting that the ASA pipeline inherently produces higher-quality, more domain-aligned training data.
(3) our methods show consistent leading performance regardless generation model selection(SD3.5 or FLUX), and surpass commercial methods without any API fees cost, showing our method is cost-effective with efficiency to generate data suits DAOD.

\begin{figure*}[!ht]
  \centering
    \includegraphics[width=1.0\linewidth]{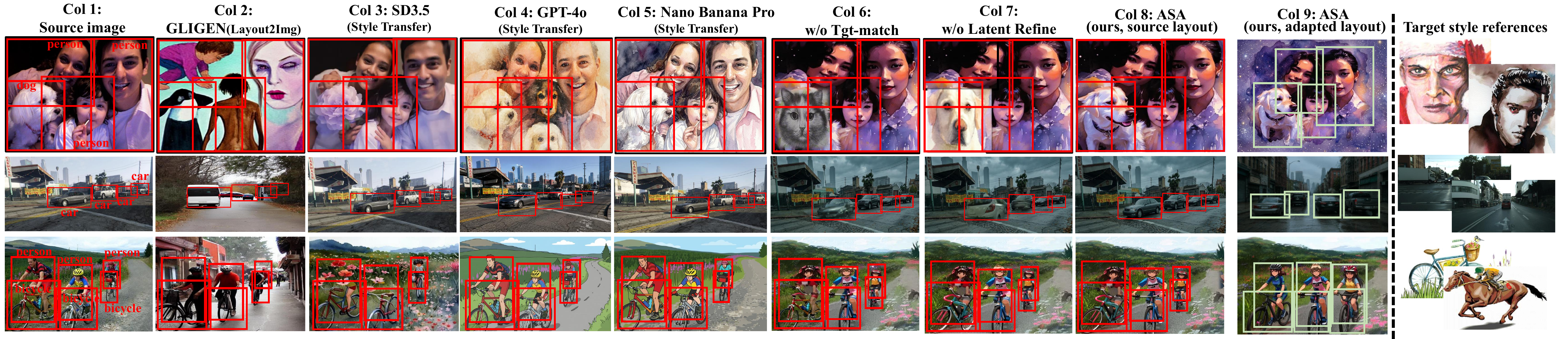}
\vspace{-1mm}
   \caption{Visualization of generated images by different methods. The three rows separately show VOC$\rightarrow$watercolor, Sim10k$\rightarrow$CityScapes and VOC$\rightarrow$Clipart adaptation. The red boxes and green boxes denote the source and adapted layout.}
   \label{fig:visualize}
\end{figure*}

\begin{figure}
    \centering
    \includegraphics[width=0.95\linewidth]{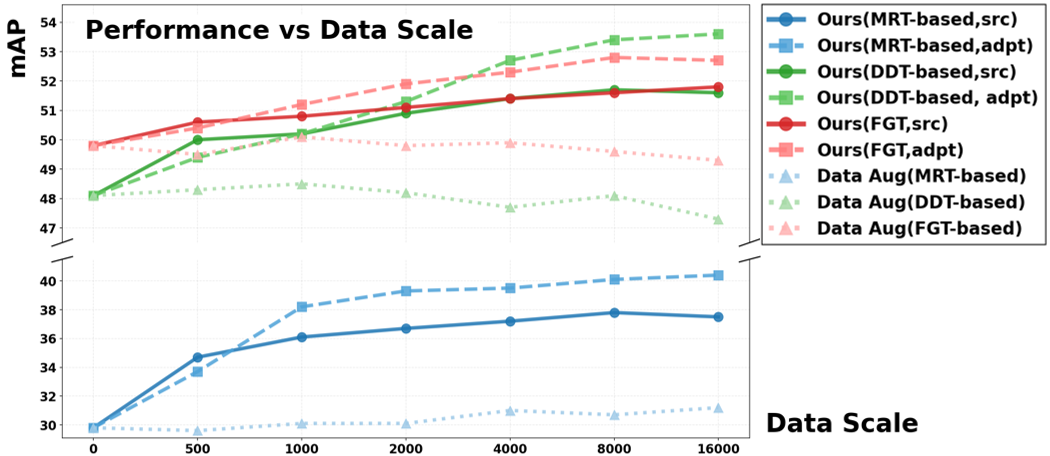}
    \caption{Influence of generated data scale.}
    \label{fig:scale}
\end{figure}

\noindent\textbf{Influence of data scale.} 
In theory, our ASA can generate data at any scale for training.
1) As shown in Fig.\ref{fig:scale}, increasing the volume of generated data for training on different baselines consistently enhances performance on VOC $\rightarrow$ Clipart, with 8000 images show best balance between performance and computation overhead.
2) We also compare with data augmentation strategy(``Data Aug"), which augments the original data with regular strategies(flip, rotate, color jitter, etc). Results show using our data consistently outperforms data augmentation by a large margin, which highlights our gains indeed come from high-quality target-domain data rather than just using larger data scale.

\noindent\textbf{Comparison on layout design choice.}
We analyze the effect of different layout configurations.
In Tab.\ref{tab:random_vs_strict},
1) training with random layout-generated images (``Random") yields lower performance compared to our source layout(``\textbf{\textit{src.}}"), which denotes source layout preserves essential detection priors that are difficult to replicate with random placement.
2) Directly using pseudo target layout-generated images shows sub-optimal gain compared to us, since the target label number is fixed with a limited number. Instead our adapted layout(``\textbf{\textit{adpt.}}") learns the inherent target layout distribution to yield more diversed layout for generation, showing better generalization.
3) We also experiment to refine the pseudo target layout labels and see how performance changes. Specifically, we used our refined DAOD model to generate higher-quality target pseudo labels, then retrain our structure alignment module with these refined labels and re-generate images for training(``\textbf{\textit{adpt.}*}"), which witnesses further gains, indicating our method can iteratively self-improve.

\noindent\textbf{Comparison of design choice for visual-conditioned Target Instance Pasting.}  We also delve into different design choices within instance pasting stage with two variant attempts: 1) To maintain high visual quality of target instance, instead of resizing it, we paste it into the predefined region and modify the bounding box size according to the original target instance size. (``w/o resize"); 2) To introduce more global context for better feature matching, instead of cropping and resizing, we use entire image feature(``global feature''). In Tab.~\ref{ablate:visual}, all of our designs show valid performance gain over the baseline(Line 1), validating that our pipeline has robust quality assurance for DAOD image generation by introducing target-domain instances.

\begin{table}[t]
    \centering
  
    \begin{minipage}[b]{0.42\linewidth}
      \centering
     
      \resizebox{\textwidth}{!}{
      \begin{tabular}{c|c}
         \toprule
        Method & mAP \\
        \midrule
         Baseline(MRT) & 29.8 \\
         Random & 31.9\\
          Pseudo Target & 35.4 \\
         \textbf{Ours(\textit{src.})} & 37.8\\
         \textbf{Ours(\textit{adpt.})} & 40.1 \\
         \textbf{Ours(\textit{adpt.})*} & 41.0\\
        
        \bottomrule
      \end{tabular}}      %
       \caption{Ablation on layout designs. ``\textit{adpt.}*": iterately refine pseudo target label for training.}

      \label{tab:random_vs_strict}
    \end{minipage}
      \hfill
    \begin{minipage}[b]{0.50\linewidth}
      \centering
     
      \resizebox{\textwidth}{!}{
      \begin{tabular}{c|c}
        \toprule
        Method & mAP \\
        \midrule
        Baseline(MRT) & 29.8 \\
        \textbf{Ours(w/o resize)}&  37.3\\
        \textbf{Ours(global feature)}& 36.7\\
        \textbf{Ours}& \textbf{40.1}\\
        \bottomrule
      \end{tabular}} %
      \caption{Ablation on the target pasting design choice. ``Resize": resize instance into target location. ``Global feature": use global image feature for matching.}
      \label{ablate:visual}
    \end{minipage}
    
\end{table}

\noindent\textbf{Generated Data Quality Analysis.} 
1) \textit{\textbf{Quantitative analysis:}} In Tab.\ref{tab:data_quality}, we report variance within generated data(\textit{Diversity}), Gram matrix similarity between generated/target data(\textit{faithfulness}), precision of the pseudo label of our data(\textit{Label Clarity}), which show promising results and outperform other methods, proving high-quality.
2) \textit{\textbf{Qualititive analysis:}} User study over 300 generated images(rate 1-5, 5 the best) on \textit{style alignment}, \textit{layout accuracy} and \textit{overall quality} show our generated data show high quality opt for DAOD task that is close to commercial models.

\begin{table}[]
    \centering
    
    \resizebox{0.47\textwidth}{!}{
    \begin{tabular}{c| c c c c ccc c}
      \toprule
           & Var$\uparrow$& Gram 
           Sim$\uparrow$ & Precision$\uparrow$ & Style$\uparrow$ & Layout$\uparrow$ & Quality$\uparrow$& mAP$\uparrow$ \\
           \midrule
           GLIGEN& 1.13& 0.52 & 94.3& 1.37 &4.05  & 3.21 & 30.1 \\
           SD3.5 & 1.11& 0.58 & 82.9& 3.76 &3.52  & 3.77 & 35.5\\
           StyleShot& 1.08 & 0.69 & 92.7 & 3.93 & 3.88 & 4.18 & 34.7\\
           GPT-4o & 1.18 & 0.83 & 93.2 & 3.88 & 4.05& 4.51& 36.7 \\
           Nano Banana Pro & \textbf{1.28} & 0.87 & 94.4 & 3.87 & \textbf{4.22} & \textbf{4.74} & 38.0\\
           \midrule
           Ours & 1.17 & \textbf{0.89}  & \textbf{95.8} & \textbf{4.20} & 4.18 & 4.24  & \textbf{38.2} \\
           \bottomrule
      \end{tabular}}    \vspace{-1mm}
    \caption{Data quality analysis and user study.}

    \label{tab:data_quality}
\end{table}

\noindent\textbf{Qualitative visualization analysis.}
Fig.\ref{fig:visualize} shows images generated by different methods. We compare
\textit{Layout-to-image} model represented by GLIGEN\cite{li2023gligen}, advanced  \textit{Style Transfer} model Stable-Diffusion 3.5,  GPT-4o and Nano Banana Pro to transfer image into target styles. 
We also provide images of our model that equipped with different modules. We observe:
1) \textit{Layout-to-Image} method(col 2) fails to incorporate target domain style and instances, leading the images being unsatisfactory for domain adaptation learning. 2) \textit{Style Transfer} methods might fail to faithfully maintain the given position(red boxes constraint), leading to deviated location((\textit{cars} in row 2, col 4)), or even lead to wrong instance categories(\textit{dog} is transformed as \textit{flower} in row 1, col 3). 3)As for the designs within our method, without target domain instance matching(col 6), erroneous predictions (\textit{cat} in row 1, col 6) are incorporated, leading to incorrect labels. 
Without latent refinement(col 7), the integrated target domain instances exhibit disharmonious color styles and visible splicing artifacts. With full designs of appearance module, our ASA(col 8) integrated the target domain instance and style while accurately preserving source layout. Further integrating structure alignment(col 9) yields more diverse layout close to target domain distribution while preserving label accuracy as well as target appearance that are close to the target style references(col 10). Notably, our generation stays robust across different domains, from general daily content to autonomous driving scenarios, and can handle cases with different scene complexity (e.g., complex layouts in the third row and small objects in second row.).

\section{Conclusion}
In this paper, we proposed ASA, a data generation pipeline for domain adaptive object detection. We identified two key demands for effective DAOD data generation: appearance alignment with accurate object detection label preservation and scene structure alignment. To address these, we designed an appearance alignment module with progressive inpainting module for instance style and appearance transfer, along with a structure alignment module for layout adaptation to resemble the target domain layout distribution. ASA offers flexible configurations: a training-free source-layout mode, and an adapted-layout mode for different domain adaptation scenarios. Integrated with three DAOD baselines and evaluated on four benchmarks, ASA achieves state-of-the-art performance on both generation configurations, validating the effectiveness and practicality of our data-centric approach and the potential of generative augmentation for DAOD.

\section*{Acknowledgments}
This work was supported by the
grants from the National Natural Science Foundation of China (62372014, 62571009), Beijing Nova Program and Beijing Natural Science Foundation 4252040.

\bibliography{aaai2027}

\end{document}